%% file: dual_isa_invariants_MMT.tex
\documentclass[11pt,a4paper]{article}
\usepackage[margin=2.5cm]{geometry}
\usepackage{amsmath,amssymb,amsthm,mathtools,bm,booktabs}
\usepackage[hidelinks]{hyperref}

\newtheorem{theorem}{Theorem}
\newtheorem{proposition}{Proposition}
\newtheorem{corollary}{Corollary}
\newtheorem{lemma}{Lemma}
\theoremstyle{definition}
\newtheorem{definition}{Definition}
\theoremstyle{remark}
\newtheorem{remark}{Remark}

\newcommand{\du}[1]{\underline{#1}}
\newcommand{\dv}[1]{\underline{\bm{#1}}}
\newcommand{\vb}[1]{\bm{#1}}
\newcommand{\tr}[1]{\breve{#1}}
\newcommand{\D}{\mathbb{D}}
\renewcommand{\Re}{\operatorname{Re}}
\newcommand{\sgn}{\operatorname{sgn}}

\input{numbers.tex}

\title{Screw-axis invariants of rigid-body trajectories as dual invariants:\\ arbitrary-order correspondence with the hyper-state,\\ multidual computation and dual QR factorization}
\author{Daniel Condurache\\[2pt]
{\small ``Gheorghe Asachi'' Technical University of Iasi, D. Mangeron Street no.~59, 700050 Iasi, Romania}\\
{\small \texttt{daniel.condurache@tuiasi.ro}}}
\date{}

\begin{document}
\maketitle

\begin{abstract}
The six time-based invariants of De Schutter for the coordinate-free description of rigid-body motion trajectories are shown to be the real and dual parts of three dual numbers, defined directly from the dual angular velocity $\dv\omega=\vb\omega+\varepsilon\vb v$ and its first two time derivatives: $\du I_1=|\dv\omega|$, $\du I_2=|\dv\omega\times\dot{\dv\omega}|/|\dv\omega|^2$, $\du I_3=\det(\dv\omega,\dot{\dv\omega},\ddot{\dv\omega})\,|\dv\omega|/|\dv\omega\times\dot{\dv\omega}|^2$. The main result is an arbitrary-order correspondence: the derivatives of every order of the dual angular velocity are generated from the invariants by an exact recurrence, and, in the regular case, the hyper-state of order $n+1$ of the motion and the jets of the three dual invariants of orders $n$, $n-1$, $n-2$ determine each other through a triangular system that shows which new derivative each invariant contributes at each order. With the multidual differential transform both directions become exact algebra: the invariants and their derivatives are computed from the hyper-state of order $N$ without numerical differentiation, and the hyper-state of order $N$ is rebuilt from them. The frame attached to the instantaneous screw axis is the dual geodesic trihedron of the fixed polode, i.e.\ the Frenet frame of the fixed axode; $\du I_2$ is the dual speed of the pole along the polode and $\du I_3/\du I_2$ its dual geodesic curvature. The closed forms of the translational invariants follow in one line each, bi-invariance and the relation between fixed-frame and body-frame invariants become dual identities, and the ``extended QR decomposition'' and $SU$-decomposition of recent bi-invariant descriptors are identified with the QR factorization over the dual numbers, written here in explicit form. For a six-revolute arm, the invariants of the end-effector trajectory and their derivatives are obtained exactly from the joint trajectories; with finite differences of sampled poses, the error of their first derivatives grows from $2.6\times10^{-7}$ to $1.6\times10^{-3}$ when the step is reduced from $10^{-2}$ to $10^{-3}$. The second-order dual instantaneous invariants of Bottema and Roth are recovered as a special case, and on intervals of pure translation or of constant direction of the instantaneous screw axis, which lie outside the regular case, the invariants are defined by extending the homogeneity of the dual formulas to the dual unit. All statements are verified numerically.
\end{abstract}


\section{Introduction}

Coordinate-free descriptors of motion trajectories are used to recognize and to generalize motions independently of the reference frames in which they are recorded \cite{DeSchutter2010,WuLi2009,Vochten2015,Vochten2023,Verduyn2024,Verduyn2026}. For rigid-body motion, De Schutter \cite{DeSchutter2010} introduced a minimal and complete set of six time-based invariants: the rotational and translational velocities $\omega_1,v_1$ about and along the instantaneous screw axis (ISA), and four velocities $\omega_2,v_2,\omega_3,v_3$ of a frame attached to the ISA. These invariants are obtained in \cite{DeSchutter2010} component by component, from vector formulas: $v_2$ through the perpendicular from the origin to the ISA and its derivative, and $v_3$ through the position of the central point along the ISA and its derivative, leading to a lengthy closed form \cite[Appendix~A]{DeSchutter2010}; the invariance of $v_3$ under a change of the fixed frame is stated to ``proceed along the same lines'' as that of $v_2$ \cite[Appendix~B]{DeSchutter2010}. Later work replaced the analytic formulas by the factorization of a matrix of three twists into a screw transformation and a ``twice upper-triangular'' matrix, computed by an ``extended QR decomposition'' \cite{Verduyn2024} and formalized as the $SU$-decomposition \cite{Verduyn2026}. None of \cite{DeSchutter2010,Verduyn2024,Verduyn2026} computes with dual numbers; \cite{Verduyn2024} mentions the dual-number derivation of the ISA frame in \cite{Stachel2000} as background. In \cite[eqs.~(30)--(32)]{Verduyn2024} the twist and its first two derivatives with respect to a progress parameter are written in the ISA frame as a twice upper-triangular matrix whose entries are the ISA invariants.

Instantaneous invariants of spatial motion have a long history in theoretical kinematics. Veldkamp \cite{Veldkamp1967} introduced canonical systems and instantaneous invariants in spatial kinematics; Bottema and Roth \cite{BottemaRoth1990} develop instantaneous invariants in a canonical frame and, in their final chapter, combine the second-order invariants into dual numbers. Veldkamp \cite{Veldkamp1976} developed the differential geometry of dual curves and dual spherical kinematics, including the dual geodesic trihedron of a dual curve and its application to the polodes of a spatial motion; Stachel \cite{Stachel2000} related the instantaneous invariants of a motion to the dual invariants of its axodes; the Blaschke frame of a ruled surface as a dual curve is discussed, e.g., in \cite{AbdelBaky2003}. These works characterize the geometry of the motion at an instant, in a canonical frame or along the axodes; they do not address the trajectory descriptor of \cite{DeSchutter2010}, its closed-form computation from measured twists, or its reconstruction.

This paper shows that the descriptor of \cite{DeSchutter2010} and its recent refinements \cite{Verduyn2024,Verduyn2026} live naturally in the algebra of dual vectors, and that the multidual algebra \cite{Condurache2025} extends them to arbitrary order. The contributions are:
\begin{enumerate}
\item[(a)] three dual invariants $\du I_1,\du I_2,\du I_3$, defined by one-line formulas from the dual angular velocity and its first two derivatives, whose real and dual parts are the six invariants of \cite{DeSchutter2010} (Theorem~\ref{thm:DS}); the frame of the ISA is the dual geodesic trihedron of the fixed polode (Theorem~\ref{thm:frenet});
\item[(b)] a one-line proof of bi-invariance, including that of $v_3$, and the relation between fixed-frame and body-frame invariants \cite[eqs.~(41),(42)]{DeSchutter2010} as a single dual identity (Propositions~\ref{prop:bi},~\ref{prop:body});
\item[(c)] the identification of the three dual invariants with the dual invariants of the fixed polode in Veldkamp's dual spherical kinematics \cite{Veldkamp1976}, and the recovery of the second-order dual instantaneous invariants of Bottema and Roth \cite{BottemaRoth1990} as a special case (Section~\ref{sec:classical});
\item[(d)] the identification of the decompositions of \cite{Verduyn2024,Verduyn2026} with the QR factorization over the dual numbers \cite{PennestriStefanelli2007,Xu2024}, with explicit formulas for the screw frame and the triangular factor, and of which the triangular form \cite[eq.~(32)]{Verduyn2024} is the case of the dual angular velocity and its derivatives (Theorems~\ref{thm:frenet},~\ref{thm:qr});
\item[(e)] an exact recurrence for the derivatives of every order of the dual angular velocity, whose first two steps are, in real-and-dual split form, \cite[eqs.~(30),(31)]{Verduyn2024}, and the resulting correspondence between the hyper-state of order $n+1$ and the jets of the dual invariants (Theorem~\ref{thm:order});
\item[(f)] the exact computation of the invariants and of all their derivatives from the hyper-state through the multidual differential transform, and the converse reconstruction of the hyper-state (Section~\ref{sec:multidual});
\item[(g)] the reconstruction of the motion from the invariants by two dual Poisson equations (Section~\ref{sec:rec});
\item[(h)] an example in which the invariants of the end-effector trajectory of a six-revolute arm and their derivatives are computed exactly from the joint trajectories, compared with a computation from sampled poses (Section~\ref{sec:6R}).
\end{enumerate}
All results are obtained directly in dual and multidual algebra. Section~\ref{sec:num} verifies every statement numerically.

\section{Dual and multidual preliminaries}\label{sec:prelim}

\subsection{Dual numbers and dual vectors}

A dual number is $\du a=a+\varepsilon a_0$, $a,a_0\in\mathbb R$, $\varepsilon\neq0$, $\varepsilon^2=0$; $\Re\du a=a$. It is invertible if and only if $a\neq0$, with $\du a^{-1}=a^{-1}-\varepsilon a_0/a^2$. Dual numbers are not ordered; for $a\neq0$ we write $\sgn\du a:=\sgn a$. For a real function $f$ differentiable at $a$ the dual extension is defined by
\begin{equation}\label{eq:ext}
f(a+\varepsilon a_0):=f(a)+\varepsilon\,a_0\,f'(a),
\end{equation}
i.e.\ as the tangent map of $f$ \cite{Condurache2026,Condurache2025}; it is not obtained from a series expansion.

Dual vectors $\dv a=\vb a+\varepsilon\vb a_0\in\D^3$ carry the $\D$-bilinear dot and cross products and the $\D$-trilinear determinant, e.g.\ $\dv a\cdot\dv b=\vb a\cdot\vb b+\varepsilon(\vb a\cdot\vb b_0+\vb a_0\cdot\vb b)$.

\begin{definition}[Modulus of a dual vector]\label{def:mod}
For $\dv a$ with $\vb a\neq\vb0$, the modulus is the dual number obtained by the dual extension \eqref{eq:ext} of the square root at $\dv a\cdot\dv a=\|\vb a\|^2+2\varepsilon\,\vb a\cdot\vb a_0$:
\begin{equation}\label{eq:mod}
|\dv a|:=\sqrt{\dv a\cdot\dv a}=\|\vb a\|+\varepsilon\,\frac{\vb a\cdot\vb a_0}{\|\vb a\|},\qquad |\dv a|^2=\dv a\cdot\dv a .
\end{equation}
For a pure dual vector the convention $|\varepsilon\vb a_0|:=\varepsilon\|\vb a_0\|$ is used.
\end{definition}

For $\vb a\neq\vb 0$, $\dv a=|\dv a|\,\dv e$ with $\dv e\cdot\dv e=1$. Unit dual vectors $\dv e=\vb e+\varepsilon\,\vb r\times\vb e$ ($\vb r$ any point of the line) represent directed lines \cite{Veldkamp1976,Stachel2000}. For two lines with dual angle $\du\varphi=\varphi+\varepsilon\varphi_0$ \cite[eqs.~(15),(16)]{Veldkamp1976}, \cite[eq.~(5)]{Stachel2000}:
\begin{equation}\label{eq:cross}
\dv g\cdot\dv h=\cos\du\varphi,\qquad \dv g\times\dv h=\sin\du\varphi\;\dv n,
\end{equation}
where $\dv n$ is the line of the common perpendicular. A rigid displacement $(\vb Q,\vb p)$ acts on dual vectors through the dual orthogonal tensor
\begin{equation}\label{eq:dualrot}
\du{\vb Q}=(\vb I+\varepsilon\,\vb p\times)\vb Q,\qquad \du{\vb Q}^{\!\top}\du{\vb Q}=\vb I,\quad \det\du{\vb Q}=1,
\end{equation}
which preserves dot and cross products, determinants and moduli; its columns are the axes of the frame $(\vb Q,\vb p)$, as lines, and they meet at $\vb p$; cf.\ \cite[Thm.~5.2]{Veldkamp1976}.

\begin{lemma}\label{lem:frame}
Let $\du{\vb Q}(t)=(\vb I+\varepsilon\,\vb p\times)\vb Q$ be differentiable. Then $\du{\vb Q}^{\!\top}\dot{\du{\vb Q}}=\du{\vb i}\times$ with $\du{\vb i}=\vb\nu+\varepsilon\vb u$, where $\vb\nu\times=\vb Q^\top\dot{\vb Q}$ is the angular velocity of the frame and $\vb u=\vb Q^\top\dot{\vb p}$ the velocity of its origin, both in frame coordinates.
\end{lemma}
\begin{proof}
$\du{\vb Q}^{\!\top}=\vb Q^\top(\vb I-\varepsilon\,\vb p\times)$ and $\dot{\du{\vb Q}}=\dot{\vb Q}+\varepsilon(\dot{\vb p}\times\vb Q+\vb p\times\dot{\vb Q})$, hence
$\du{\vb Q}^{\!\top}\dot{\du{\vb Q}}=\vb Q^\top\dot{\vb Q}+\varepsilon\,\vb Q^\top(\dot{\vb p}\times)\vb Q=\vb\nu\times+\varepsilon\,(\vb Q^\top\dot{\vb p})\times$.
\end{proof}

\subsection{Multidual numbers and the multidual differential transform}

Following \cite{Condurache2025}, the multidual numbers of order $n$ are $\hat x=x+x_1\varepsilon+\dots+x_n\varepsilon^n$, $x,x_k\in\mathbb R$, with $\varepsilon\neq0$, $\varepsilon^{n+1}=0$ (here $\varepsilon$ denotes the multidual unit; the dual unit of the previous subsection is written $\varepsilon_0$ whenever both appear). The hyper-multidual (HMD) numbers are the dual numbers with multidual components, $\hat{\du x}=\hat x+\varepsilon_0\hat x_0$ \cite[Sec.~5]{Condurache2025}. A real function $f$ of class $C^n$ is extended to multidual arguments by \cite[eq.~(6)]{Condurache2025}
\begin{equation}\label{eq:mdext}
f(\hat x)=f(x)+\sum_{k=1}^n\frac{(\Delta\hat x)^k}{k!}\,f^{(k)}(x),\qquad \Delta\hat x=\hat x-x ,
\end{equation}
which preserves products \cite[Prop.~1]{Condurache2025}. For an HMD argument the extension is taken in two stages: $f$ is first extended to a dual function by \eqref{eq:ext}, and this dual function is then extended to HMD arguments $\hat{\du x}=\du x+\du x_1\varepsilon+\dots+\du x_n\varepsilon^n$ by \eqref{eq:mdext} with $\du x$ in place of $x$ and $\Delta\hat{\du x}=\hat{\du x}-\du x$ \cite[eq.~(103)]{Condurache2025}; $\Delta\hat{\du x}$ has no term of order zero in $\varepsilon$. For $f$ of class $C^{n+1}$ and $\hat{\du x}=\hat x+\varepsilon_0\hat x_0$ this is
\begin{equation}\label{eq:hmdext}
f(\hat{\du x})=f(\hat x)+\varepsilon_0\,\hat x_0\,f'(\hat x),
\end{equation}
with $f(\hat x)$ and $f'(\hat x)$ given by \eqref{eq:mdext}. Applying \eqref{eq:mdext} directly with the real part $x$ and $\hat{\du x}-x$ would omit the term in $\varepsilon_0\varepsilon^n$. The multidual differential transform of a time function $f$ of class $C^n$ is \cite[eqs.~(40),(46)]{Condurache2025}
\begin{equation}\label{eq:transform}
\tr f=f+\varepsilon\dot f+\dots+\frac{\varepsilon^n}{n!}f^{(n)}=e^{\varepsilon D}f ,
\end{equation}
and it commutes with sums, products, compositions with extended functions and time differentiation \cite[Thm.~1]{Condurache2025}. Applied to the dual orthogonal tensor $\du{\vb R}=(\vb I+\varepsilon_0\vb\rho\times)\vb R$ of the pose, it gives the HMD orthogonal tensor $\tr{\du{\vb R}}$ \cite[Thm.~4]{Condurache2025}, which holds the pose and its derivatives up to order $n$, i.e.\ the hyper-state of order $n$; equivalently, $\hat{\du{\vb\Psi}}=\tr{\du{\vb R}}\du{\vb R}^{\!\top}$ holds the acceleration fields of orders $1,\dots,n$ \cite[eqs.~(111)--(115)]{Condurache2025}.

\section{The dual angular velocity and three dual invariants}\label{sec:dual}

Let a rigid body move with rotational velocity $\vb\omega(t)$, and let $\vb v(t)$ be the velocity of the body point that instantaneously coincides with the origin of the fixed frame. With $\du{\vb R}$ the dual orthogonal tensor of the pose, the dual angular velocity is
\begin{equation}\label{eq:dualomega}
\dv\omega=\vb\omega+\varepsilon\vb v,\qquad \dot{\du{\vb R}}\,\du{\vb R}^{\!\top}=\dv\omega\times .
\end{equation}
Under a displacement $(\vb Q_0,\vb p_0)$ of the fixed frame, $\dv\omega\mapsto\du{\vb Q}_0\dv\omega$; $\dv\omega$ does not depend on the frame attached to the body. For $\vb\omega\neq\vb0$, $\dv\omega=|\dv\omega|\,\dv e_t$, where $\dv e_t$ is the ISA as a directed line and, by \eqref{eq:mod}, $|\dv\omega|=\|\vb\omega\|+\varepsilon\,\vb\omega\cdot\vb v/\|\vb\omega\|$.

\begin{definition}[Dual ISA invariants]\label{def:inv}
Let $\vb\omega\neq\vb0$ and $\vb\omega\times\dot{\vb\omega}\neq\vb0$ (regular case). Define
\begin{equation}\label{eq:inv}
\du I_1=|\dv\omega|,\qquad
\du I_2=\frac{|\dv\omega\times\dot{\dv\omega}|}{|\dv\omega|^2},\qquad
\du I_3=\frac{\det(\dv\omega,\dot{\dv\omega},\ddot{\dv\omega})\,|\dv\omega|}{|\dv\omega\times\dot{\dv\omega}|^2}.
\end{equation}
\end{definition}
All divisions are by dual numbers with non-zero real part. The regular case excludes the pure translation, $\vb\omega=\vb0$, which is treated in Proposition~\ref{prop:transl}, and the case of an ISA of constant direction, treated in Proposition~\ref{prop:cyl}. Since $(\dv\omega\times\dot{\dv\omega})\times(\dv\omega\times\ddot{\dv\omega})=\det(\dv\omega,\dot{\dv\omega},\ddot{\dv\omega})\,\dv\omega$ is an identity of dual vector algebra, $\du I_3$ may equally be written with this double cross product.

\begin{theorem}[Dual geodesic trihedron of the fixed polode]\label{thm:frenet}
In the regular case let
\begin{equation}\label{eq:triad}
\dv e_t=\frac{\dv\omega}{|\dv\omega|},\qquad
\dv e_b=\frac{\dv\omega\times\dot{\dv\omega}}{|\dv\omega\times\dot{\dv\omega}|},\qquad
\dv e_n=\dv e_b\times\dv e_t ,
\end{equation}
and $\du{\vb Q}=[\dv e_t\;\dv e_n\;\dv e_b]$. Then $\du{\vb Q}$ is dual orthogonal and
\begin{equation}\label{eq:frenet}
\dot{\dv e}_t=\du I_2\,\dv e_n,\qquad
\dot{\dv e}_n=-\du I_2\,\dv e_t+\du I_3\,\dv e_b,\qquad
\dot{\dv e}_b=-\du I_3\,\dv e_n,
\end{equation}
that is, $\dot{\du{\vb Q}}=\du{\vb Q}\,(\du{\vb i}\times)$ with $\du{\vb i}=(\du I_3,0,\du I_2)^\top$. Moreover
\begin{equation}\label{eq:QU}
[\dv\omega\;\dot{\dv\omega}\;\ddot{\dv\omega}]=\du{\vb Q}
\begin{bmatrix}
\du I_1 & \dot{\du I}_1 & \ddot{\du I}_1-\du I_1\du I_2^2\\
0 & \du I_1\du I_2 & 2\dot{\du I}_1\du I_2+\du I_1\dot{\du I}_2\\
0 & 0 & \du I_1\du I_2\du I_3
\end{bmatrix}.
\end{equation}
\end{theorem}
\begin{proof}
$\dv e_t$, $\dv e_b$ are unit and $\dv e_t\cdot\dv e_b=0$ since $\dv\omega\cdot(\dv\omega\times\dot{\dv\omega})=0$; hence the triad is dual orthonormal and right-handed. Write $\dv\omega=\du I_1\dv e_t$. From $\dv e_t\cdot\dv e_t=1$, $\dv e_t\cdot\dot{\dv e}_t=0$; from $\dot{\dv\omega}=\dot{\du I}_1\dv e_t+\du I_1\dot{\dv e}_t$ we get $\dv\omega\times\dot{\dv\omega}=\du I_1^2\,\dv e_t\times\dot{\dv e}_t$, so $\dot{\dv e}_t\cdot\dv e_b=0$ and $\dot{\dv e}_t=\du\kappa\,\dv e_n$ with $\du\kappa=\dot{\dv e}_t\cdot\dv e_n$. Then $\dv\omega\times\dot{\dv\omega}=\du I_1^2\du\kappa\,\dv e_b$, and dotting with $\dv e_b$ gives $|\dv\omega\times\dot{\dv\omega}|=\du I_1^2\du\kappa$, i.e.\ $\du\kappa=\du I_2$. Differentiating $\dv e_i\cdot\dv e_j=\delta_{ij}$ gives $\dot{\dv e}_n\cdot\dv e_t=-\du I_2$, $\dot{\dv e}_n\cdot\dv e_n=0$, $\dot{\dv e}_b\cdot\dv e_t=0$; set $\du\tau=\dot{\dv e}_n\cdot\dv e_b=-\dot{\dv e}_b\cdot\dv e_n$. Then $\dot{\dv\omega}=\dot{\du I}_1\dv e_t+\du I_1\du I_2\dv e_n$ and
$\ddot{\dv\omega}=(\ddot{\du I}_1-\du I_1\du I_2^2)\dv e_t+(2\dot{\du I}_1\du I_2+\du I_1\dot{\du I}_2)\dv e_n+\du I_1\du I_2\du\tau\,\dv e_b$, which is \eqref{eq:QU} with $\du\tau$ in place of $\du I_3$. Taking determinants, $\det(\dv\omega,\dot{\dv\omega},\ddot{\dv\omega})=\du I_1^3\du I_2^2\du\tau=|\dv\omega\times\dot{\dv\omega}|^2\du\tau/|\dv\omega|$, so $\du\tau=\du I_3$.
\end{proof}

\begin{remark}
Split into real and dual parts, with time replaced by a progress parameter, \eqref{eq:QU} is \cite[eq.~(32)]{Verduyn2024}, obtained there by differentiating the twist written in the moving frame \cite[eqs.~(27),(30),(31)]{Verduyn2024}. Here it follows from \eqref{eq:frenet} and is extended to every order in Section~\ref{sec:order}.
\end{remark}

\begin{theorem}[Identification with De Schutter's invariants]\label{thm:DS}
Let $\omega_k,v_k$ ($k=1,2,3$) be the time-based invariants of \cite[eqs.~(3)--(8)]{DeSchutter2010}, computed from the twist expressed in the fixed frame, with the orientations of the ISA and of its common normal fixed by $\Re\du I_1>0$ and $\Re\du I_2>0$. Then
\begin{equation}\label{eq:ident}
\du I_k=\omega_k+\varepsilon v_k,\qquad k=1,2,3 .
\end{equation}
\end{theorem}
\begin{proof}
For $k=1$, \eqref{eq:mod} gives $\|\vb\omega\|+\varepsilon\,\vb\omega\cdot\vb v/\|\vb\omega\|$, which is \cite[eqs.~(9),(13)]{DeSchutter2010}. By \eqref{eq:cross}, the common perpendicular of the neighbouring lines $\dv e_t(t)$ and $\dv e_t(t+h)$ is the normalized $\dv e_t(t)\times\dv e_t(t+h)$, whose limit for $h\to0^+$ is $\dv e_t\times\dot{\dv e}_t/|\dv e_t\times\dot{\dv e}_t|=\dv e_b$ (for $h<0$ the normalized expression has the opposite sign; \cite[Sec.~2.1]{DeSchutter2010} takes the common normal with the ISA at the next instant). Hence $\du{\vb Q}$ is the ISA frame of \cite[Sec.~2.1]{DeSchutter2010}: its first axis is the ISA, $\dv e_b$ is the common normal (the $y$-axis of \cite{DeSchutter2010}), and its origin, where the three lines meet, is the central point. By Lemma~\ref{lem:frame} the real and dual parts of the components of $\du{\vb i}$ are the rotational and translational velocities of this frame along its own axes, which define $\omega_2,v_2$ (about and along the common normal) and $\omega_3,v_3$ (about and along the ISA) \cite[eqs.~(4)--(7)]{DeSchutter2010}. By Theorem~\ref{thm:frenet} these components are $\du I_2$ and $\du I_3$, and the component along $\dv e_n$ vanishes, in agreement with the twist of the ISA frame used in \cite[Sec.~2.4]{DeSchutter2010}.
\end{proof}

\begin{corollary}[Closed forms]\label{cor:closed}
Write $\dv\omega\times\dot{\dv\omega}=\vb N+\varepsilon\vb N_0$ and $\det(\dv\omega,\dot{\dv\omega},\ddot{\dv\omega})=D+\varepsilon D_0$, i.e.\ $\vb N=\vb\omega\times\dot{\vb\omega}$, $\vb N_0=\vb v\times\dot{\vb\omega}+\vb\omega\times\dot{\vb v}$, $D=\det(\vb\omega,\dot{\vb\omega},\ddot{\vb\omega})$ and $D_0=\det(\vb v,\dot{\vb\omega},\ddot{\vb\omega})+\det(\vb\omega,\dot{\vb v},\ddot{\vb\omega})+\det(\vb\omega,\dot{\vb\omega},\ddot{\vb v})$, the real and dual parts of \eqref{eq:inv} are
\begin{align}
\omega_1&=\|\vb\omega\|, & v_1&=\frac{\vb\omega\cdot\vb v}{\|\vb\omega\|},\\
\omega_2&=\frac{\|\vb N\|}{\|\vb\omega\|^2}, & v_2&=\frac{(\vb N\cdot\vb N_0)\|\vb\omega\|^2-2\|\vb N\|^2(\vb\omega\cdot\vb v)}{\|\vb N\|\,\|\vb\omega\|^4},\\
\omega_3&=\frac{D\,\|\vb\omega\|}{\|\vb N\|^2}, & v_3&=\frac{\bigl[D_0\|\vb\omega\|^2+D\,(\vb\omega\cdot\vb v)\bigr]\|\vb N\|^2-2D\,\|\vb\omega\|^2(\vb N\cdot\vb N_0)}{\|\vb\omega\|\,\|\vb N\|^4}.
\end{align}
They replace the three-step derivation \cite[eqs.~(17)--(23)]{DeSchutter2010} and the closed form \cite[eq.~(A1)]{DeSchutter2010}.
\end{corollary}

\begin{remark}
Definition~\ref{def:inv} gives the signed invariants of \cite[eqs.~(11),(16),(26)]{DeSchutter2010} for the orientation $\Re\du I_1>0$, $\Re\du I_2>0$; De Schutter fixes these orientations by continuity along the trajectory \cite[Sec.~2.1]{DeSchutter2010}. Reversing an axis of the triad is a constant rotation by $\pi$, which leaves the dual Darboux vector $\du I_3\dv e_t+\du I_2\dv e_b$ unchanged and changes only its components: reversing the ISA, $\du{\vb Q}\mapsto\du{\vb Q}\operatorname{diag}(-1,-1,1)$, changes the signs of $\du I_1$ and $\du I_3$; reversing the common normal, $\du{\vb Q}\mapsto\du{\vb Q}\operatorname{diag}(1,-1,-1)$, changes the sign of $\du I_2$ only. The geometric invariants of \cite[Sec.~3.5]{DeSchutter2010} follow by dividing $\du I_k$ by the (real) rate of advancement.
\end{remark}

\begin{proposition}[Bi-invariance]\label{prop:bi}
$\du I_1,\du I_2,\du I_3$ are invariant under any displacement of the fixed frame and independent of the frame attached to the body.
\end{proposition}
\begin{proof}
A displacement of the fixed frame replaces $\dv\omega,\dot{\dv\omega},\ddot{\dv\omega}$ by $\du{\vb Q}_0\dv\omega,\du{\vb Q}_0\dot{\dv\omega},\du{\vb Q}_0\ddot{\dv\omega}$ with constant $\du{\vb Q}_0$, which preserves moduli, cross products and determinants. $\dv\omega$ does not depend on the body frame.
\end{proof}
This covers $v_2$ and $v_3$ at once, including the case left without proof in \cite[Appendix~B]{DeSchutter2010}.

\begin{proposition}[Body-frame invariants]\label{prop:body}
Let $\dv\omega_b=\du{\vb R}^{\!\top}\dv\omega$ be the dual angular velocity in the body frame. Its invariants are
\begin{equation}\label{eq:body}
\du I_1^{\,b}=\du I_1,\qquad \du I_2^{\,b}=\du I_2,\qquad \du I_3^{\,b}=\du I_3-\du I_1 ,
\end{equation}
which is \cite[eqs.~(41),(42)]{DeSchutter2010}, obtained there from the relation between the twists of the ISA frame, body and world \cite[eq.~(43)]{DeSchutter2010}, as a single dual identity.
\end{proposition}
\begin{proof}
From \eqref{eq:dualomega}, $\dot{\dv\omega}_b=\du{\vb R}^{\!\top}\dot{\dv\omega}$; hence $|\dv\omega_b|=|\dv\omega|$, $\dv\omega_b\times\dot{\dv\omega}_b=\du{\vb R}^{\!\top}(\dv\omega\times\dot{\dv\omega})$, and the frame \eqref{eq:triad} of $\dv\omega_b$ is $\du{\vb Q}^{b}=\du{\vb R}^{\!\top}\du{\vb Q}$. Then $\du{\vb Q}^{b\top}\dot{\du{\vb Q}}{}^{b}=-\du{\vb Q}^{\!\top}(\dv\omega\times)\du{\vb Q}+\du{\vb Q}^{\!\top}\dot{\du{\vb Q}}=(\du{\vb i}-\du I_1\vb e_1)\times$, using $\du{\vb Q}^{\!\top}\dv\omega=\du I_1\vb e_1$. Theorem~\ref{thm:frenet} applied to $\dv\omega_b$ gives the result.
\end{proof}

\begin{proposition}[Pure translation]\label{prop:transl}
For a constant dual number $\du\lambda$ with $\Re\du\lambda>0$, the formulas \eqref{eq:inv} satisfy $\du I_1(\du\lambda\dv\omega)=\du\lambda\,\du I_1(\dv\omega)$, $\du I_2(\du\lambda\dv\omega)=\du I_2(\dv\omega)$, $\du I_3(\du\lambda\dv\omega)=\du I_3(\dv\omega)$. Let $\vb\omega=\vb0$ on an interval, so that $\dv\omega=\varepsilon\vb v$ there, with $\vb v\times\dot{\vb v}\neq\vb0$. On such an interval we take as definition the extension of this homogeneity to $\du\lambda=\varepsilon$:
\begin{equation}\label{eq:transl}
\du I_1=\varepsilon\|\vb v\|,\qquad \du I_2=\frac{\|\vb v\times\dot{\vb v}\|}{\|\vb v\|^2},\qquad \du I_3=\frac{\det(\vb v,\dot{\vb v},\ddot{\vb v})\,\|\vb v\|}{\|\vb v\times\dot{\vb v}\|^2},
\end{equation}
in agreement with $|\varepsilon\vb v|=\varepsilon\|\vb v\|$ (Definition~\ref{def:mod}). These are the invariants of a pure translation in \cite[Sec.~2.3.1, eqs.~(30),(31)]{DeSchutter2010}, obtained there by replacing $\vb\omega$ with $\vb v$; here they follow from the homogeneity of \eqref{eq:inv}. The triad \eqref{eq:triad} evaluated on $\vb v$ is a real frame $\vb Q$ whose first axis has the direction of the translation; its origin is not determined, and with a fixed origin the dual parts of $\du I_2,\du I_3$ vanish, whereas \cite{DeSchutter2010} leaves $v_2,v_3$ undefined. The same real invariants appear in \cite[Sec.~III-C2, eq.~(38)]{Verduyn2024}, where the frame is placed at the origin of the body frame and moves with it, so that its twist has the translational component $\|\vb v\|$ \cite[eq.~(36)]{Verduyn2024}; both placements are admissible because the origin is not determined, and \cite{Verduyn2024} notes that the factorization \cite[eq.~(16)]{Verduyn2024} is not unique in this case. With \eqref{eq:transl}, the reconstruction equations \eqref{eq:poisson} give $\dv\omega=\varepsilon\|\vb v\|\vb Q\vb e_1=\varepsilon\vb v$, i.e.\ a constant orientation and $\dot{\vb\rho}=\vb v$.
\end{proposition}
\begin{proof}
For $\Re\du\lambda>0$, $|\du\lambda\dv a|=\sqrt{\du\lambda^2\,\dv a\cdot\dv a}=\du\lambda|\dv a|$ by \eqref{eq:ext}; the cross product and the determinant scale by $\du\lambda^2$ and $\du\lambda^3$, which gives the homogeneity. On the real vector $\vb v$ the triad \eqref{eq:triad} is real and orthonormal, and Theorem~\ref{thm:frenet} holds with real $\du I_2,\du I_3$, since its proof uses only the algebra of the triad. The last statement follows from $\dot{\du{\vb R}}=(\varepsilon\vb v\times)\du{\vb R}$, whose real part gives $\dot{\vb R}=\vb 0$ and whose dual part gives $\dot{\vb\rho}=\vb v$.
\end{proof}

\begin{proposition}[ISA of constant direction]\label{prop:cyl}
In the regular case, with $\dv N=\dv\omega\times\dot{\dv\omega}$ and $\dot{\dv N}=\dv\omega\times\ddot{\dv\omega}$,
\begin{equation}\label{eq:I3alt}
\du I_3=\frac{\det(\dv e_t,\dv N,\dot{\dv N})}{|\dv N|^2},
\end{equation}
which is invariant under $\dv N\mapsto\du\lambda\dv N$ for constant $\du\lambda$ with $\Re\du\lambda>0$. Let now $\vb\omega\neq\vb0$ and $\vb\omega\times\dot{\vb\omega}=\vb0$ on an interval, so that the ISA keeps a constant direction $\vb e$ and its axode is a cylinder; then $\dv N=\varepsilon\vb N_0$ and $\dot{\dv N}=\varepsilon\dot{\vb N}_0$ are pure dual, and we assume $\vb N_0\neq\vb0$. On such an interval we take as definition the extension of the homogeneity of \eqref{eq:I3alt} to $\du\lambda=\varepsilon$, and that of $\dv e_b$ in \eqref{eq:triad}, which gives
\begin{gather}
\dv e_t=\frac{\dv\omega}{|\dv\omega|},\qquad \dv e_n=\frac{\vb N_0}{\|\vb N_0\|}\times\dv e_t,\qquad \dv e_b=\dv e_t\times\dv e_n,\label{eq:cyltriad}\\
\du I_1=|\dv\omega|,\qquad \du I_2=\frac{|\varepsilon\vb N_0|}{|\dv\omega|^2}=\varepsilon\,\frac{\|\vb N_0\|}{\|\vb\omega\|^2},\qquad \du I_3=\frac{\det(\dv e_t,\vb N_0,\dot{\vb N}_0)}{\|\vb N_0\|^2}.\label{eq:cylinv}
\end{gather}
Then: (i) $(\dv e_t,\dv e_n,\dv e_b)$ is a dual orthonormal triad whose axes meet at the foot $\vb p_\perp=\vb\omega\times\vb v/\|\vb\omega\|^2$ of the perpendicular from the origin to the ISA, so that its origin describes an orthogonal section of the cylindrical axode; (ii) the frame equations \eqref{eq:frenet} hold with \eqref{eq:cylinv}; (iii) $\du I_2=\varepsilon\|\dot{\vb p}_\perp\|$ and $\du I_3=\det(\vb e,\dot{\vb p}_\perp,\ddot{\vb p}_\perp)/\|\dot{\vb p}_\perp\|^2$, a real number: these are $v_2$ \cite[eq.~(33)]{DeSchutter2010} and, with sign, $\omega_3$ \cite[eq.~(34)]{DeSchutter2010}, while $v_3=0$, which \cite{DeSchutter2010} leaves undefined; (iv) the invariants \eqref{eq:cylinv} are invariant under any displacement of the fixed frame; (v) the reconstruction equations \eqref{eq:poisson} hold unchanged.
\end{proposition}
\begin{proof}
In the regular case $\dv N=|\dv N|\,\dv e_b$, so $\dot{\dv N}=\tfrac{d}{dt}|\dv N|\,\dv e_b-|\dv N|\,\du I_3\,\dv e_n$ by \eqref{eq:frenet}, and $\det(\dv e_t,\dv N,\dot{\dv N})=-|\dv N|^2\du I_3\det(\dv e_t,\dv e_b,\dv e_n)=|\dv N|^2\du I_3$; the homogeneity is that of the determinant and of the modulus. In the cylindrical case write $\vb\omega=f\vb e$ with $f\neq0$ and $\vb e$ constant. Then $\vb N_0=\vb v\times\dot{\vb\omega}+\vb\omega\times\dot{\vb v}=f\,\vb e\times\dot{\vb v}-\dot f\,\vb e\times\vb v$, and differentiating $\vb p_\perp=\vb e\times\vb v/f$ gives $\vb N_0=f^2\dot{\vb p}_\perp$; hence $\vb N_0\perp\vb e$, $\dot{\vb N}_0\perp\vb e$, $\vb d:=\vb N_0/\|\vb N_0\|=\dot{\vb p}_\perp/\|\dot{\vb p}_\perp\|$ and $\|\vb N_0\|/\|\vb\omega\|^2=\|\dot{\vb p}_\perp\|$. (i) With $\dv e_t=\vb e+\varepsilon\,\vb p_\perp\times\vb e$ and $\vb d\perp\vb e$, $\vb d\times\dv e_t=\vb d\times\vb e-\varepsilon(\vb d\cdot\vb p_\perp)\vb e$, which by \eqref{eq:cross} is the common perpendicular of the line $\vb d$ through the origin and the ISA; it meets the ISA at $\vb p_\perp$, since $\vb p_\perp\perp\vb e$. Thus $\du{\vb Q}=[\dv e_t\;\dv e_n\;\dv e_b]=(\vb I+\varepsilon\,\vb p_\perp\times)[\vb e\;\;\vb d\times\vb e\;\;\vb d]$, and $\vb p_\perp\cdot\vb e=0$ along the motion. (ii)--(iii) By Lemma~\ref{lem:frame}, $\vb e$ being constant and $\vb d$ turning about $\vb e$, the real part of $\du{\vb Q}^{\!\top}\dot{\du{\vb Q}}$ is $(\vb e\cdot\vb d\times\dot{\vb d},0,0)\times$ and its dual part is $(\vb Q^\top\dot{\vb p}_\perp)\times=(0,0,\|\dot{\vb p}_\perp\|)\times$. Here $\vb e\cdot\vb d\times\dot{\vb d}=\det(\vb e,\vb N_0,\dot{\vb N}_0)/\|\vb N_0\|^2=\det(\vb e,\dot{\vb p}_\perp,\ddot{\vb p}_\perp)/\|\dot{\vb p}_\perp\|^2$, and the dual part of $\det(\dv e_t,\vb N_0,\dot{\vb N}_0)$ is $(\vb p_\perp\times\vb e)\cdot(\vb N_0\times\dot{\vb N}_0)=0$, because $\vb N_0\times\dot{\vb N}_0$ is parallel to $\vb e$. Hence $\du{\vb i}=(\du I_3,0,\du I_2)$ with \eqref{eq:cylinv}. (iv) Under a constant $\du{\vb Q}_0$, $\dv N$ and $\dot{\dv N}$ have zero real parts, so their dual parts transform as real vectors, $\vb N_0\mapsto\vb Q_0\vb N_0$; moduli and determinants are preserved. (v) The equations \eqref{eq:poisson} use only $\du{\vb i}$ and $\du I_1$.
\end{proof}
If moreover $\vb N_0=\vb0$, the ISA is fixed in space, $\du I_2=0$, and the frame and $\du I_3$ are not determined; \cite[Sec.~2.3.2]{DeSchutter2010} likewise leaves $\omega_3$ undefined. The choice of the orthogonal section as the path of the frame origin is the one suggested in \cite[Sec.~4]{Stachel2000} for cylindrical ruled surfaces, on which the Frenet equations of the axode do not determine the canonical frame.

\begin{remark}[Definitions, not limits]\label{rem:notlimit}
The homogeneity holds for invertible factors and motivates \eqref{eq:transl} and \eqref{eq:cylinv}, which are definitions on the two singular classes and not limits of \eqref{eq:inv}. Limits of the regular formulas depend on the way the class is approached. For $\vb v=t\,\vb e_1$, both families $\vb\omega_\delta=\vb e_3+\delta t\,\vb e_1$ and $\vb\omega_\delta=\vb e_3+\delta t\,\vb e_2$ are regular for $\delta\neq0$ and tend, as $\delta\to0$, to the same motion with $\vb\omega=\vb e_3$; at $t=0$ the dual part of $\du I_2$, which equals $\vb N\cdot\vb N_0/(\|\vb N\|\,\|\vb\omega\|^2)$ there, is $\sgn\delta$ for the first family, i.e.\ $+1$ or $-1$ according to the side from which $\delta$ tends to $0$, and $0$ for the second, whereas \eqref{eq:cylinv} gives $\|\vb N_0\|/\|\vb\omega\|^2=1$, the value of \cite[eq.~(33)]{DeSchutter2010}.
\end{remark}

\section{Classical interpretation}\label{sec:classical}

\paragraph{Polodes and Veldkamp's dual spherical kinematics.}
The dual angular velocity of a dual spherical motion and its pole are introduced in \cite[Sec.~11]{Veldkamp1976}; for the dual motion associated with a spatial motion, $|\dv\omega|=\omega(1+\varepsilon h)$ with $h$ the reduced pitch \cite[eq.~(70)]{Veldkamp1976}, which is $\du I_1$. The pole $\dv e_t(t)$ describes the fixed polode \cite[Sec.~14]{Veldkamp1976}, the image of the fixed axode \cite[Secs.~16,~18]{Veldkamp1976}, and the triad of Theorem~\ref{thm:frenet} is its dual geodesic trihedron \cite[Sec.~8]{Veldkamp1976}: $\dv e_n$ has the sense of $\dot{\dv e}_t$ and $\dv e_b=\dv e_t\times\dv e_n$. Its dual velocity along the polode is $\du u=|\dot{\dv e}_t|$ \cite[eq.~(53)]{Veldkamp1976} and, with $\du\gamma_1$ the dual geodesic curvature of the fixed polode \cite[eqs.~(33),(37)]{Veldkamp1976}, $\dot{\dv e}_b=-\du u\,\du\gamma_1\dv e_n$. Comparing with \eqref{eq:frenet},
\begin{equation}\label{eq:veldkamp}
\du I_2=\du u,\qquad \du I_3=\du u\,\du\gamma_1 .
\end{equation}
For the moving polode, \eqref{eq:body} gives $\du I_3^{\,b}=\du u\,\du\gamma_2=\du I_3-\du I_1$, i.e.\ $\du\gamma_1-\du\gamma_2=\du I_1/\du u$, which is Veldkamp's relation \cite[eq.~(58)]{Veldkamp1976}, from which his dual counterpart of the Euler--Savary formula \cite[eq.~(59)]{Veldkamp1976} follows; the same relation is \cite[Thm.~4]{Stachel2000} for the axodes. Equivalently, $(\dv e_t,\dv e_n,\dv e_b)$ is the Frenet frame of the fixed axode as a ruled surface, and \eqref{eq:frenet} are its Frenet equations \cite[eqs.~(10),(11)]{Stachel2000} with $\du\lambda=\du I_2$, $\du\mu=\du I_3$. It is not the Frenet frame of the dual curve $\dv\omega(t)$, whose tangent has the direction of $\dot{\dv\omega}$: $\dv e_t$ is the radial direction of that curve. Thus the descriptor of \cite{DeSchutter2010} consists, in dual form, of the dual angular velocity and the dual invariants of the fixed polode, written with time as parameter. In particular $v_2/\omega_2$ is the distribution parameter of the axodes \cite[eq.~(13.15)]{Veldkamp1967}, \cite[Thm.~1]{Stachel2000}.

\paragraph{The dual instantaneous invariants of Bottema and Roth.}
In a canonical frame and with a normalized motion parameter, Bottema and Roth \cite[Ch.~II, Secs.~5,~6]{BottemaRoth1990} describe the motion up to second order by $\sigma_0,e,\lambda,\mu$, and combine them into the dual numbers \cite[Ch.~XIII, eq.~(5.4)]{BottemaRoth1990}
\begin{equation}\label{eq:BR}
\du\omega=1-\varepsilon\sigma_0,\qquad \du\beta_3=-\varepsilon\lambda,\qquad \du\beta_2=e(1-\varepsilon\mu),
\end{equation}
with their line coordinates $\vb q'=\vb q\times\vb x$, opposite to the moment convention used here. For the same motion, the first two columns of the matrix in \eqref{eq:QU} are
\begin{equation}\label{eq:BRours}
\du I_1=1+\varepsilon\sigma_0,\qquad \dot{\du I}_1=\varepsilon\lambda,\qquad \du I_1\du I_2=e(1+\varepsilon\mu),
\end{equation}
so \eqref{eq:BR} is recovered from the dual factorization \eqref{eq:QU}, restricted to second order and to the normalized parameter, after the change of sign of the dual parts required by the moment convention (verified in Section~\ref{sec:num}).

\section{The QR factorization over the dual numbers}\label{sec:qr}

The QR decomposition of a dual matrix was introduced by Pennestr\`\i{} and Stefanelli \cite[Sec.~5.6]{PennestriStefanelli2007}, who computed it by a dual version of the modified Gram--Schmidt procedure and noted that they could not find a formula giving the factors directly in terms of the real and dual parts. Xu et al.\ \cite[Thm.~2.2]{Xu2024} obtained the dual parts of the factors from the real QR decomposition of the real part, through a skew-symmetric matrix that solves a generalized Sylvester equation. For three dual vectors we use the factorization in the following closed form, written with dual moduli and cross products, whose columns have the line-geometric meaning given by \eqref{eq:cross}; the contribution of this section is the identification in Corollary~\ref{cor:bilts}.

\begin{theorem}[Dual QR factorization]\label{thm:qr}
Let $\dv x_1,\dv x_2,\dv x_3\in\D^3$ with $\Re\dv x_1\neq\vb0$ and $\Re(\dv x_1\times\dv x_2)\neq\vb0$. There is a unique dual orthogonal $\du{\vb Q}$ with $\det\du{\vb Q}=1$ and a unique upper-triangular dual matrix $\du{\vb U}$ with $\Re\du u_{11}>0$, $\Re\du u_{22}>0$, such that $[\dv x_1\;\dv x_2\;\dv x_3]=\du{\vb Q}\,\du{\vb U}$. Explicitly,
\begin{equation}\label{eq:qr}
\dv q_1=\frac{\dv x_1}{|\dv x_1|},\quad
\dv q_3=\frac{\dv x_1\times\dv x_2}{|\dv x_1\times\dv x_2|},\quad
\dv q_2=\dv q_3\times\dv q_1,\qquad \du u_{ij}=\dv q_i\cdot\dv x_j\ (i\le j),
\end{equation}
and
\begin{equation}\label{eq:diag}
\du u_{11}=|\dv x_1|,\qquad \du u_{22}=\frac{|\dv x_1\times\dv x_2|}{|\dv x_1|},\qquad \du u_{33}=\frac{\det(\dv x_1,\dv x_2,\dv x_3)}{|\dv x_1\times\dv x_2|}.
\end{equation}
\end{theorem}
\begin{proof}
Existence: \eqref{eq:qr} defines a right-handed dual orthonormal triad, $\dv x_1=|\dv x_1|\dv q_1$, and $\dv x_2\cdot\dv q_3=0$, so $\dv x_2=\du u_{12}\dv q_1+\du u_{22}\dv q_2$; from $\dv x_1\times\dv x_2=\du u_{11}\du u_{22}\dv q_3$ one gets $\du u_{22}$ in \eqref{eq:diag} with $\Re\du u_{22}>0$, and $\du u_{33}$ follows from $\det(\dv x_1,\dv x_2,\dv x_3)=\du u_{11}\du u_{22}\du u_{33}$.
Uniqueness: $\dv x_1=\du u_{11}\dv q_1$ with $\dv q_1$ unit and $\Re\du u_{11}>0$ forces $\dv q_1=\dv x_1/|\dv x_1|$; $\dv x_2=\du u_{12}\dv q_1+\du u_{22}\dv q_2$ gives $\dv x_1\times\dv x_2=\du u_{11}\du u_{22}\,\dv q_1\times\dv q_2$ with $\Re(\du u_{11}\du u_{22})>0$, so $\dv q_1\times\dv q_2$ is the unit dual vector $\dv q_3$ in \eqref{eq:qr}, which is the third column because $\det\du{\vb Q}=1$; then $\dv q_2=\dv q_3\times\dv q_1$ and $\du{\vb U}=\du{\vb Q}^{\!\top}[\dv x_1\;\dv x_2\;\dv x_3]$.
\end{proof}

\begin{corollary}\label{cor:bilts}
Identify a $6\times3$ real matrix $\begin{bmatrix}\vb A\\ \vb B\end{bmatrix}$ with the dual matrix $\du{\vb A}=\vb A+\varepsilon\vb B$, and the screw transformation $\begin{bmatrix}\vb Q&\vb0\\ (\vb p\times)\vb Q&\vb Q\end{bmatrix}$ with \eqref{eq:dualrot}. Then:
\begin{enumerate}
\item the extended QR decomposition of \cite[Sec.~IV-A]{Verduyn2024}, applied to the twist and its first two derivatives with respect to the progress parameter, and the $SU$-decomposition of \cite[Thm.~1]{Verduyn2026}, applied to three successive screws, are the dual QR factorization of Theorem~\ref{thm:qr}; their twelve numbers are the real and dual parts of the six entries $\du u_{ij}$, $i\le j$;
\item the moving frame and the twelve numbers are given in closed form by \eqref{eq:qr}, and for the derivative columns by \eqref{eq:QU}, without the linear system for the origin of the moving frame \cite[eqs.~(47)--(49)]{Verduyn2024}, \cite[eqs.~(14)--(20)]{Verduyn2026};
\item the regularity conditions \cite[eq.~(7)]{Verduyn2026} are the invertibility of the dual numbers $|\dv x_1|$ and $|\dv x_1\times\dv x_2|$;
\item the geometric interpretation proved in \cite[Appendix~A]{Verduyn2026} follows from \eqref{eq:cross}: $\dv q_1$ is the screw axis of $\dv x_1$, $\dv q_3$ is the common perpendicular of the axes of $\dv x_1$ and $\dv x_2$, and the origin is their common point;
\item the relations \cite[eqs.~(33)--(35)]{Verduyn2024} between the twelve numbers and the ISA invariants are the real and dual parts of $\du I_1=\du u_{11}$, $\du I_2=\du u_{22}/\du u_{11}$, $\du I_3=\du u_{33}/\du u_{22}$.
\end{enumerate}
\end{corollary}

\section{Arbitrary order}\label{sec:order}

\begin{theorem}[Recurrence of arbitrary order]\label{thm:order}
In the regular case, let $\du{\vb Q}=[\dv e_t\;\dv e_n\;\dv e_b]$ and $\du{\vb i}=(\du I_3,0,\du I_2)^\top$ as in Theorem~\ref{thm:frenet}. Define the dual vectors $\dv c_k$ by
\begin{equation}\label{eq:rec}
\dv c_0=(\du I_1,0,0)^\top,\qquad \dv c_{k+1}=\dot{\dv c}_k+\du{\vb i}\times\dv c_k\quad(k\ge0).
\end{equation}
Then, for every $k\ge0$,
\begin{equation}\label{eq:omk}
\dv\omega^{(k)}=\du{\vb Q}\,\dv c_k .
\end{equation}
Moreover, for $k\ge2$,
\begin{equation}\label{eq:lead}
\dv c_k=\bigl(\du I_1^{(k)},\ \du I_1\du I_2^{(k-1)},\ \du I_1\du I_2\du I_3^{(k-2)}\bigr)^\top+\dv p_k ,
\end{equation}
where the components of $\dv p_k$ are polynomials in $\du I_1,\dots,\du I_1^{(k-1)}$, $\du I_2,\dots,\du I_2^{(k-2)}$, $\du I_3,\dots,\du I_3^{(k-3)}$. Consequently, given $\du{\vb Q}(t_0)$, the derivatives $\dv\omega,\dots,\dv\omega^{(n)}$ at $t_0$ and the values at $t_0$ of $\du I_1,\dots,\du I_1^{(n)}$, $\du I_2,\dots,\du I_2^{(n-1)}$, $\du I_3,\dots,\du I_3^{(n-2)}$ determine each other.
\end{theorem}
\begin{proof}
\eqref{eq:omk} holds for $k=0$ since $\dv\omega=\du I_1\dv e_t$. If it holds for $k$, then $\dv\omega^{(k+1)}=\dot{\du{\vb Q}}\dv c_k+\du{\vb Q}\dot{\dv c}_k=\du{\vb Q}\bigl(\du{\vb i}\times\dv c_k+\dot{\dv c}_k\bigr)=\du{\vb Q}\dv c_{k+1}$ by Theorem~\ref{thm:frenet}. For \eqref{eq:lead}: $\dv c_1=(\dot{\du I}_1,\du I_1\du I_2,0)^\top$ and $\dv c_2$ is the last column of the matrix in \eqref{eq:QU}, which has the form \eqref{eq:lead}; writing $\dv c_k=(\du c_1,\du c_2,\du c_3)^\top$, \eqref{eq:rec} reads
$\du c_1\mapsto\dot{\du c}_1-\du I_2\du c_2$, $\du c_2\mapsto\dot{\du c}_2+\du I_2\du c_1-\du I_3\du c_3$, $\du c_3\mapsto\dot{\du c}_3+\du I_3\du c_2$, and the highest derivatives of $\du I_1,\du I_2,\du I_3$ enter only through $\dot{\du c}_1,\dot{\du c}_2,\dot{\du c}_3$, which proves \eqref{eq:lead} by induction. Since $\Re\du I_1\neq0$ and $\Re\du I_2\neq0$, \eqref{eq:lead} can be solved successively for $\du I_1^{(k)}$, $\du I_2^{(k-1)}$, $\du I_3^{(k-2)}$, $k=2,\dots,n$, from $\du{\vb Q}^{\!\top}\dv\omega^{(k)}$; the converse direction is \eqref{eq:rec}--\eqref{eq:omk}.
\end{proof}

\begin{remark}
By \eqref{eq:dualomega}, $\dv\omega,\dots,\dv\omega^{(n)}$ are determined by the pose and its derivatives up to order $n+1$, i.e.\ by the hyper-state of order $n+1$, and conversely together with the pose. Theorem~\ref{thm:order} therefore states that the hyper-state of order $n+1$, modulo the two initial frames (pose and ISA frame), is equivalent to the jets of orders $n$, $n-1$, $n-2$ of $\du I_1$, $\du I_2$, $\du I_3$: $3n$ dual numbers, i.e.\ $6n$ real numbers, which is the dimension of the twist derivatives of orders $0,\dots,n$ minus the six degrees of freedom of the initial ISA frame.
\end{remark}

\section{Exact computation from the hyper-state with the multidual transform}\label{sec:multidual}

Let $\tr{\du{\vb R}}$ be the HMD transform of order $N$ of the pose (Section~\ref{sec:prelim}), and let $\partial_\varepsilon$ denote the derivative with respect to the multidual unit, $\partial_\varepsilon\sum_k a_k\varepsilon^k=\sum_k k\,a_k\varepsilon^{k-1}$. By \eqref{eq:transform}, $\partial_\varepsilon\tr f$ is the transform of $\dot f$ of order $N-1$.

\begin{proposition}[Dual angular velocity from the hyper-state]\label{prop:omegaHS}
Modulo $\varepsilon^{N}$,
\begin{equation}\label{eq:omegaHS}
\tr{\dv\omega}\times=\bigl(\partial_\varepsilon\tr{\du{\vb R}}\bigr)\,\tr{\du{\vb R}}^{\!\top}=\bigl(\partial_\varepsilon\hat{\du{\vb\Psi}}\bigr)\,\hat{\du{\vb\Psi}}^{\!\top} ,
\end{equation}
i.e.\ the transform of order $N-1$ of the dual angular velocity is obtained algebraically from the hyper-state of order $N$.
\end{proposition}
\begin{proof}
Apply the transform to $\dot{\du{\vb R}}=(\dv\omega\times)\du{\vb R}$ \eqref{eq:dualomega}: by \cite[Thm.~1]{Condurache2025}, the transform of a product is the product of transforms and that of $\dot{\du{\vb R}}$ is $\partial_\varepsilon\tr{\du{\vb R}}$ to order $N-1$; multiply on the right by $\tr{\du{\vb R}}^{\!\top}$ and use $\tr{\du{\vb R}}\tr{\du{\vb R}}^{\!\top}=\vb I$ \cite[Thm.~4]{Condurache2025}. With $\tr{\du{\vb R}}=\hat{\du{\vb\Psi}}\du{\vb R}$ and $\du{\vb R}$ constant with respect to $\varepsilon$, the second form follows.
\end{proof}

\begin{theorem}[Invariants and their derivatives from the hyper-state]\label{thm:HS}
Evaluate the formulas \eqref{eq:inv} on $\tr{\dv\omega}$, with $\dot{\dv\omega},\ddot{\dv\omega}$ replaced by $\partial_\varepsilon\tr{\dv\omega},\partial_\varepsilon^2\tr{\dv\omega}$, the modulus and the inverse taken as HMD extensions \eqref{eq:hmdext}. The results are the transforms $\tr{\du I}_1,\tr{\du I}_2,\tr{\du I}_3$, exact to orders $N-1$, $N-2$, $N-3$. Likewise \eqref{eq:triad} gives the transform of the ISA frame, exact to order $N-2$, and of its first column $\dv e_t$, exact to order $N-1$.
\end{theorem}
\begin{proof}
By Proposition~\ref{prop:omegaHS} and the commutation of the transform with time differentiation, products and extended functions \cite[Thm.~1, Prop.~1]{Condurache2025}, the transform of each expression in \eqref{eq:inv} is the same expression evaluated on transforms. Each $\partial_\varepsilon$ lowers the exact order by one; $\du I_1$, $\du I_2$, $\du I_3$ involve derivatives of $\dv\omega$ up to orders $0,1,2$.
\end{proof}

\begin{proposition}[Hyper-state from the invariant jets]\label{prop:inverse}
Conversely, given $\tr{\du I}_1,\tr{\du I}_2,\tr{\du I}_3$, the ISA frame $\du{\vb Q}(t_0)$ and the pose $\du{\vb R}(t_0)$, the transforms of the ISA frame and of the pose follow from the transformed Poisson equations
\begin{equation}\label{eq:invrec}
\partial_\varepsilon\tr{\du{\vb Q}}=\tr{\du{\vb Q}}\,(\tr{\du{\vb i}}\times),\qquad \tr{\dv\omega}=\tr{\du I}_1\,\tr{\du{\vb Q}}\,\vb e_1,\qquad \partial_\varepsilon\tr{\du{\vb R}}=(\tr{\dv\omega}\times)\,\tr{\du{\vb R}},
\end{equation}
solved coefficient by coefficient: if $\tr{\du{\vb Q}}=\sum_k\du{\vb Q}_k\varepsilon^k$ and $\tr{\du{\vb i}}=\sum_k\du{\vb i}_k\varepsilon^k$, then
\[(k+1)\,\du{\vb Q}_{k+1}=\sum_{j=0}^{k}\du{\vb Q}_j(\du{\vb i}_{k-j}\times),\]
and similarly for $\tr{\du{\vb R}}$. With $\tr{\du I}_1,\tr{\du I}_2,\tr{\du I}_3$ exact to orders $N-1$, $N-2$, $N-3$, the first column of $\tr{\du{\vb Q}}$ and $\tr{\dv\omega}$ are exact to order $N-1$, and the pose transform is exact to order $N$.
\end{proposition}
\begin{proof}
Apply the transform to $\dot{\du{\vb Q}}=\du{\vb Q}(\du{\vb i}\times)$, $\dv\omega=\du I_1\du{\vb Q}\vb e_1$ and $\dot{\du{\vb R}}=(\dv\omega\times)\du{\vb R}$, and compare the coefficients of $\varepsilon^k$. The coefficient $\du{\vb i}_m$ first enters $\du{\vb Q}_{m+1}$, so $\du{\vb Q}_0,\dots,\du{\vb Q}_{N-2}$ are exact. Since $\du{\vb i}\times\vb e_1=\du I_2\,\vb e_2$, the first column at order $N-1$ is
\[(N-1)\,\du{\vb Q}_{N-1}\vb e_1=\sum_{j=0}^{N-2}\du I_{2,N-2-j}\,\du{\vb Q}_j\vb e_2 ,\]
where $\tr{\du I}_2=\sum_m\du I_{2,m}\varepsilon^m$; it involves $\tr{\du I}_2$ up to order $N-2$ and no coefficient of $\tr{\du I}_3$ of order $N-2$, which multiplies $(\vb e_1\times)\vb e_1=\vb0$. Hence $\tr{\dv\omega}=\tr{\du I}_1\tr{\du{\vb Q}}\vb e_1$ is exact to order $N-1$ and, by the third equation, $\tr{\du{\vb R}}$ to order $N$.
\end{proof}

Theorem~\ref{thm:HS} and Proposition~\ref{prop:inverse} make Theorem~\ref{thm:order} computable in both directions with exact algebra: the invariants and their derivatives are obtained from the hyper-state without numerical differentiation, and the hyper-state is rebuilt from the invariant jets.

\section{Reconstruction}\label{sec:rec}

Given $\du I_1(t),\du I_2(t),\du I_3(t)$ on an interval, the initial ISA frame $\du{\vb Q}(t_0)$ and the initial pose $\du{\vb R}(t_0)$, the motion follows from two dual Poisson equations:
\begin{equation}\label{eq:poisson}
\dot{\du{\vb Q}}=\du{\vb Q}\,(\du{\vb i}\times),\quad \du{\vb i}=(\du I_3,0,\du I_2)^\top;\qquad
\dv\omega=\du I_1\,\du{\vb Q}\,\vb e_1;\qquad
\dot{\du{\vb R}}=(\dv\omega\times)\,\du{\vb R} .
\end{equation}
The first is the motion of the frame common to the two axodes, the second the dual velocity along their common generator. This is the reconstruction procedure of \cite[Sec.~2.4]{DeSchutter2010}, written with the same dual algebra in both steps; either equation may be integrated with dual orthogonal tensors or with dual quaternions, and Proposition~\ref{prop:inverse} provides the local hyper-state at any instant.

\section{Numerical verification}\label{sec:num}

The test motion has orientation $\vb R=\vb R_z(a)\vb R_y(b)\vb R_x(c)$, with $a=0.7\sin1.3t+0.2t$, $b=0.5\cos0.9t+0.3$, $c=0.4\sin(2.1t+0.5)$, and position $\vb\rho=(0.3\cos t,\ 0.2\sin1.7t,\ 0.1t^2)$; all time derivatives are obtained symbolically. The scripts that produce every number below are provided as supplementary material.

Table~\ref{tab:inv} lists the dual invariants \eqref{eq:inv} at three instants and their largest deviations from: the formulas of \cite{DeSchutter2010} (eqs.~(9), (13), (14), (23), (26)--(29); the derivative of the central-point coordinate in (29) by central differences, step $10^{-5}$; $\omega_2$ by (14), which is the real part of $\du I_2$ itself, and $\omega_3$ by the double cross product (26), not by the determinant of \eqref{eq:inv}; $v_1,v_2,v_3$ follow De Schutter's own construction through the perpendicular foot and the central point); the extended QR decomposition with relations (33)--(35) of \cite{Verduyn2024}; and Proposition~\ref{prop:body} against \cite[eq.~(42)]{DeSchutter2010}.

\input{table_invariants.tex}

Table~\ref{tab:order} reports the multidual computations of Sections~\ref{sec:order}--\ref{sec:multidual} with the HMD transform of order $N=6$ of the pose: the deviation of the transform of $\dv\omega$ obtained by Proposition~\ref{prop:omegaHS} from its symbolic derivatives (orders $0$--$5$); the deviation of the zeroth-order coefficients of $\tr{\du I}_k$ (Theorem~\ref{thm:HS}) from \eqref{eq:inv}; the deviation of their coefficients of orders $1,\dots,N-1$ ($\du I_1$), $1,\dots,N-2$ ($\du I_2$) and $1,\dots,N-3$ ($\du I_3$) from an independent reference, the derivatives of \eqref{eq:inv} divided by $k!$, computed by numerical differentiation in 40-digit arithmetic (relative to $\max(1,|\cdot|)$); the relative deviation of $\du{\vb Q}^{\!\top}\dv\omega^{(k)}$ from the recurrence \eqref{eq:rec}, $k=0,\dots,3$, all computed in HMD arithmetic; and the deviation of the pose transform of order $N$ rebuilt by Proposition~\ref{prop:inverse} from the exact hyper-state, with the unavailable coefficient of $\tr{\du I}_3$ of order $N-2$ set to zero.

\input{table_order.tex}

In addition: a displacement of the fixed frame changes the invariants by at most \VERframe{} (Proposition~\ref{prop:bi}); on 1000 random triples of screws the algorithm of \cite[eqs.~(10)--(20)]{Verduyn2026} and the formulas \eqref{eq:qr} agree to \VERdutir{} in all twelve numbers (Theorem~\ref{thm:qr}); for the second-order canonical motion of \cite[Ch.~II, Sec.~6]{BottemaRoth1990} with $\sigma_0=0.3$, $e=1.4$, $\lambda=-0.4$, $\mu=0.55$, the relations \eqref{eq:BRours} hold to \VERbr{}; and integrating \eqref{eq:poisson} on $t\in[0.3,2.4]$ with \VERn{} midpoint steps of the exponential map reproduces the final body orientation to \VERrot{} (Frobenius norm), its position to \VERpos{}, and the final ISA frame to \VERframerec{}. For a pure translation with $\vb\rho=(0.3\cos t+0.2t,\ 0.2\sin1.7t,\ 0.1t^2)$, as a consistency check, the invariants \eqref{eq:transl} agree with \cite[eqs.~(30),(31)]{DeSchutter2010} to $3\times10^{-17}$, and the same reconstruction reproduces the final position to $3.6\times10^{-8}$ and the final frame to $1.4\times10^{-7}$. For an ISA of constant direction, with $\vb R=\vb R_z(a)$, $a=0.7\sin1.3t+t$ and the same $\vb\rho$ as the test motion, the invariants \eqref{eq:cylinv} agree with \cite[eqs.~(33),(34)]{DeSchutter2010} (a consistency check, since $\vb N_0=\|\vb\omega\|^2\dot{\vb p}_\perp$) to $9\times10^{-16}$, the frame equations \eqref{eq:frenet} hold for the triad \eqref{eq:cyltriad} to $2\times10^{-9}$ (central differences, step $10^{-6}$), a displacement of the fixed frame changes the invariants by at most $4.4\times10^{-16}$, and the reconstruction \eqref{eq:poisson} with $4000$ steps reproduces the final orientation to $6.9\times10^{-9}$ and the final position to $6.0\times10^{-8}$.

\section{Example: end-effector trajectory of a six-revolute arm}\label{sec:6R}

The multidual path of Section~\ref{sec:multidual} computes the invariants of a trajectory and all their derivatives exactly whenever the hyper-state is available in closed form. For a serial arm this is the case: the hyper-state of the end-effector follows from the joint trajectories by the multidual transform \cite{Condurache2025}. Consider the six-revolute arm of \cite[Sec.~4.1.2, Example~4.5]{LynchPark2017} (a UR5), whose joint lines in the zero configuration are $\dv\ell_i=\vb l_i+\varepsilon\,\vb r_i\times\vb l_i$ (Table~\ref{tab:6Raxes}), with end-effector pose $\du{\vb M}=(\vb I+\varepsilon\,\vb p_M\times)\vb R_M$ in that configuration, $\vb R_M=\begin{bmatrix}-1&0&0\\0&0&1\\0&1&0\end{bmatrix}$, $\vb p_M=(0.817,\ 0.191,\ -0.006)$~m. For a revolute joint the dual angle is real, and $\exp(q\,\dv\ell\times)=\vb I+\sin q\,(\dv\ell\times)+(1-\cos q)(\dv\ell\times)^2$. Replacing each joint angle by its transform $\tr q_i$, with $\sin\tr q_i$ and $\cos\tr q_i$ given by \eqref{eq:mdext}, gives the HMD transform of the end-effector pose,
\begin{equation}\label{eq:6Rpose}
\tr{\du{\vb R}}=\prod_{i=1}^{6}\bigl[\vb I+\sin\tr q_i\,(\dv\ell_i\times)+(1-\cos\tr q_i)(\dv\ell_i\times)^2\bigr]\,\du{\vb M},
\end{equation}
i.e.\ the hyper-state of order $N$ of the end-effector, without differentiation. This requires the joint trajectories in closed form, as they are when planned (polynomials, splines or harmonic laws); for measured joint angles the differentiation is moved to the joint level, where it acts on six scalar signals. Proposition~\ref{prop:omegaHS} and Theorem~\ref{thm:HS} then give $\tr{\du I}_1,\tr{\du I}_2,\tr{\du I}_3$, exact to orders $N-1$, $N-2$, $N-3$, and Proposition~\ref{prop:inverse} rebuilds the hyper-state of order $N$ from them.

\begin{table}[ht]\centering\small
\caption{Joint lines $\dv\ell_i=\vb l_i+\varepsilon\,\vb r_i\times\vb l_i$ in the zero configuration (metres) and joint trajectories $q_i(t)=a_i+b_i\sin(c_it+\varphi_i)$ (rad).}\label{tab:6Raxes}
\begin{tabular}{ccccccc}\toprule
$i$ & $\vb l_i$ & $\vb r_i$ & $a_i$ & $b_i$ & $c_i$ & $\varphi_i$\\\midrule
1 & $(0,0,1)$ & $(0,0,0)$ & $0.3$ & $0.5$ & $1.1$ & $0$\\
2 & $(0,1,0)$ & $(0,0,0.089)$ & $-0.8$ & $0.4$ & $1.7$ & $0.5$\\
3 & $(0,1,0)$ & $(0.425,0,0.089)$ & $1.2$ & $0.6$ & $0.9$ & $1.0$\\
4 & $(0,1,0)$ & $(0.817,0,0.089)$ & $-0.9$ & $0.7$ & $2.3$ & $1.5$\\
5 & $(0,0,-1)$ & $(0.817,0.109,0)$ & $0.6$ & $0.5$ & $1.4$ & $2.0$\\
6 & $(0,1,0)$ & $(0.817,0,-0.006)$ & $0.4$ & $0.8$ & $1.9$ & $2.5$\\\bottomrule
\end{tabular}
\end{table}

Table~\ref{tab:6R} reports the computation with $N=6$. The reference is independent of the multidual path: the dual angular velocity is written symbolically as the sum of the joint twists, $\dv\omega=\sum_i\dot q_i\,\dv\ell_i'$, with $\dv\ell_i'$ the current joint lines, and the invariants \eqref{eq:inv} and their derivatives are evaluated in 40-digit arithmetic, the derivatives by numerical differentiation. The last rows (FD) feed the same algebra with the pose derivatives of orders $1$--$4$ estimated by centred finite differences (nine-point stencil) from exact samples of the pose with step $h$, as a computation from sampled poses would do. The exact computation agrees with the reference to about $5\times10^{-14}$ for all coefficients (deviations relative to $\max(1,|\cdot|)$); with finite differences the absolute error is $10^{-9}$--$10^{-8}$ for the invariants and $10^{-8}$--$10^{-7}$ for their first derivatives at $h=10^{-2}$, and grows when the step is reduced to $10^{-3}$, through round-off, to $10^{-3}$ for the first derivatives.

\begin{table}[ht]\centering\small
\caption{Six-revolute arm: dual invariants of the end-effector trajectory and largest deviations (HMD transform of order $N=6$).}\label{tab:6R}
\footnotesize\setlength{\tabcolsep}{4pt}
\begin{tabular}{lccc}\toprule
 & $t=0.3$ & $t=1.1$ & $t=2.4$\\\midrule
$\omega_1,\ v_1$ & $2.262631,\ -0.283993$ & $2.069189,\ -0.002222$ & $1.838052,\ -0.357441$\\
$\omega_2,\ v_2$ & $2.030646,\ 0.191674$ & $0.342541,\ 0.505681$ & $1.648849,\ 0.524894$\\
$\omega_3,\ v_3$ & $0.221514,\ -0.271560$ & $7.493293,\ -0.267079$ & $1.521321,\ -1.857592$\\\midrule
$\tr{\dv\omega}$, orders $0$--$5$, vs.\ symbolic & $2.0\times10^{-14}$ & $1.9\times10^{-14}$ & $1.3\times10^{-14}$\\
$\tr{\du I}_k$, exact orders, vs.\ reference (rel.) & $4.5\times10^{-14}$ & $3.3\times10^{-14}$ & $4.6\times10^{-14}$\\
pose, orders $0$--$6$, rebuilt & $1.0\times10^{-14}$ & $1.6\times10^{-13}$ & $1.2\times10^{-14}$\\\midrule
FD, $h=10^{-2}$: $\du I_k$ & $2.3\times10^{-9}$ & $2.0\times10^{-8}$ & $1.3\times10^{-9}$\\
FD, $h=10^{-2}$: $\dot{\du I}_k$ & $1.4\times10^{-8}$ & $2.6\times10^{-7}$ & $2.8\times10^{-8}$\\
FD, $h=10^{-3}$: $\du I_k$ & $1.0\times10^{-7}$ & $1.2\times10^{-6}$ & $4.7\times10^{-8}$\\
FD, $h=10^{-3}$: $\dot{\du I}_k$ & $2.4\times10^{-4}$ & $1.6\times10^{-3}$ & $6.6\times10^{-4}$\\\bottomrule
\end{tabular}
\end{table}

\section{Conclusions}

The six invariants of De Schutter are the real and dual parts of three dual numbers defined by one-line formulas from the dual angular velocity: its modulus, the modulus of $\dv\omega\times\dot{\dv\omega}$ divided by $|\dv\omega|^2$, and a determinant. The frame of the instantaneous screw axis is the dual geodesic trihedron of the fixed polode, i.e.\ the Frenet frame of the fixed axode; $\du I_2$ is the dual speed of the pole along the polode and $\du I_3/\du I_2$ its dual geodesic curvature, and the relation between fixed-frame and body-frame invariants is Veldkamp's relation between the dual geodesic curvatures of the polodes, from which the dual Euler--Savary formula follows. The decompositions used by recent bi-invariant descriptors are the QR factorization over the dual numbers, whose explicit form replaces the linear system for the frame origin. The construction holds at every order: an exact recurrence generates all derivatives of the dual angular velocity from the invariants, the hyper-state of order $n+1$ and the jets of the invariants determine each other, and the multidual differential transform computes the invariants and their derivatives exactly from the hyper-state of order $N$ and rebuilds the hyper-state of order $N$ from them. For a serial arm the hyper-state is available in closed form from the joint trajectories, and the invariants of the end-effector trajectory and their derivatives are then exact, whereas finite differences of sampled poses give errors that grow, through round-off, when the step is reduced. Dual and multidual algebra thus provide, in a single framework, the definition, the computation, the interpretation and the reconstruction of the screw-axis invariants of rigid-body trajectories.

\section*{CRediT authorship contribution statement}
\textbf{Daniel Condurache:} Conceptualization, Methodology, Formal analysis, Software, Validation, Writing -- original draft, Writing -- review \& editing.

\section*{Declaration of competing interest}
The author declares that he has no known competing financial interests or personal relationships that could have appeared to influence the work reported in this paper.

\section*{Data availability}
No data were used. The scripts that reproduce every number in the paper are provided as supplementary material.

\section*{Funding}
This research did not receive any specific grant from funding agencies in the public, commercial, or not-for-profit sectors.

\end{document}

%% file: numbers.tex
\newcommand{\VERframe}{$4.4\times10^{-16}$}
\newcommand{\VERdutir}{$2.8\times10^{-14}$}
\newcommand{\VERbr}{machine precision (deviation $0$ in double precision)}
\newcommand{\VERn}{$4000$}
\newcommand{\VERrot}{$9.3\times10^{-8}$}
\newcommand{\VERpos}{$9.1\times10^{-8}$}
\newcommand{\VERframerec}{$1.9\times10^{-7}$}

%% file: table_invariants.tex
\begin{table}[ht]\centering\small
\caption{Dual invariants $\du I_k=\omega_k+\varepsilon v_k$ (signed) of the test motion and largest deviations from the formulas of \cite{DeSchutter2010}, from the extended QR decomposition of \cite{Verduyn2024}, and of Proposition~\ref{prop:body} from \cite[eq.~(42)]{DeSchutter2010}.}\label{tab:inv}
\begin{tabular}{lccc}\toprule
 & $t=0.3$ & $t=1.1$ & $t=2.4$\\\midrule
$\omega_1$ & $0.837745$ & $1.078215$ & $1.022626$\\
$\omega_2$ & $1.370400$ & $1.174960$ & $0.807852$\\
$\omega_3$ & $1.931546$ & $0.464436$ & $3.000265$\\
$v_1$ & $0.015540$ & $0.252585$ & $-0.475674$\\
$v_2$ & $0.161539$ & $-0.308745$ & $1.015894$\\
$v_3$ & $-0.101743$ & $-0.187401$ & $-4.139087$\\\midrule
dev.\ from \cite{DeSchutter2010} & $1.2\times10^{-10}$ & $4.7\times10^{-11}$ & $1.6\times10^{-9}$\\
dev.\ from \cite{Verduyn2024} & $1.1\times10^{-15}$ & $6.1\times10^{-16}$ & $2.7\times10^{-15}$\\
dev.\ eq.~\eqref{eq:body} & $4.4\times10^{-16}$ & $2.2\times10^{-16}$ & $1.3\times10^{-15}$\\\bottomrule
\end{tabular}
\end{table}

%% file: table_order.tex
\begin{table}[ht]\centering\small
\caption{Multidual computations with the HMD transform of order $N=6$ of the pose: largest deviations.}\label{tab:order}
\begin{tabular}{lccc}\toprule
 & $t=0.3$ & $t=1.1$ & $t=2.4$\\\midrule
$\tr{\dv\omega}$ from \eqref{eq:omegaHS}, orders $0$--$5$ & $7.2\times10^{-16}$ & $5.6\times10^{-16}$ & $1.0\times10^{-15}$\\
$\tr{\du I}_k$, order $0$ (Theorem~\ref{thm:HS}) & $4.4\times10^{-16}$ & $3.3\times10^{-16}$ & $8.9\times10^{-16}$\\
$\tr{\du I}_k$, orders $\ge1$, vs.\ 40-digit reference & $1.9\times10^{-14}$ & $1.9\times10^{-14}$ & $1.7\times10^{-14}$\\
recurrence \eqref{eq:rec}, $k=0,\dots,3$ (relative) & $3.9\times10^{-16}$ & $2.8\times10^{-16}$ & $2.2\times10^{-15}$\\
pose transform, orders $0$--$6$ (Prop.~\ref{prop:inverse}) & $3.6\times10^{-16}$ & $5.6\times10^{-16}$ & $1.4\times10^{-15}$\\\bottomrule
\end{tabular}
\end{table}